\documentclass[11pt]{article}
\usepackage[final]{acl}
\usepackage{times}
\usepackage{latexsym}
\usepackage{amsmath}
\usepackage{amssymb}
\usepackage{booktabs}
\usepackage{graphicx}
\usepackage{microtype}
\hypersetup{pdfinfo={Title={Uniformity Masks Inconsistency: Stated vs. Logprob-Revealed Dissociation in Multi-Turn Elimination}, Author={An-Sheng Jhang}, Creator={LaTeX}, Producer={pdfTeX}}}

\title{Uniformity Masks Inconsistency: Stated vs. Logprob-Revealed Dissociation in Multi-Turn Elimination}
\author{An-Sheng Jhang \\ Dongguan University of Technology \\ \texttt{ansheng.jhang@gmail.com}}

\begin{document}
\maketitle

\begin{abstract}
In uninformative multi-turn elimination dialogues, consistency metrics reward models for preserving surviving option probability ratios. Across 15 base checkpoints (81 runs; 40,091 parsed contexts), we show that verbalized probabilities trigger a diagnostic ceiling: a per-run mean of 52.78\% across 77 verbalized runs exhibit exact-or-rounded uniformity (25.02\% exact $1/3$ plus 27.76\% rounded 33/33/34), pushing conditional consistency toward 1.0 ($r=0.9172$), while restricting to non-uniform priors renders 14/24 OpenAI paired contrasts inestimable. Using noise-free first-token \texttt{top\_logprobs=20} readouts across four OpenAI non-reasoning models (480/480 quality pass on non-colliding triplets), we find that logit-level choice propensities are only partially conserved (linear slope $\beta\in[0.34,0.67]$) and correlate strongly with $K=25$ direct sampling ($r=0.859$--$0.969$; 3/4 inside disattenuated CIs). Crucially, even when verbalized priors express clear preferences ($\text{spread}\ge 0.10$), testable OpenAI arms exhibit weak observed linear alignment with revealed logit propensities (descriptive $r\in[-0.222,+0.217]$). Direct logprobs expose bidirectional cross-model separation: GPT-4.1 zeros eliminated options ($p_{\text{invalid}}=0.0011$) with weak ratio conservation ($\beta=0.3389$), whereas GPT-4o retains stronger slope ($\beta=0.5454$) while leaking invalid mass ($p_{\text{invalid}}=0.3331$). Finally, cyclic \texttt{A/B/C} readouts are dominated by letter bias (requiring metric-then-average evaluation), exploratory Chain-of-Thought subsets exhibit dissociation, and cross-task diagnostics ($N_{\text{eff,cross-call}}=2.2525$) bound multi-candidate generalization. Code and data are available at \url{https://github.com/asj252/llm-judgment-studies}.
\end{abstract}

\section{Introduction}
\label{sec:intro}
Evaluating whether large language models (LLMs) maintain coherent beliefs without factual confounds is central to auditing probabilistic reasoning. \citet{tsujimura2026_belief_consistency} isolate this capability using uninformative three-option elimination: given three valid entities, eliminating one option should preserve the conditional probability ratio over the remaining two. Because their sampling protocol requires up to $N=5{,}000$ generations per context, it leaves open whether single-call verbalized probability elicitation \citep{tian2023just,xiong2024llms,verbalized_sampling_core,vpd2025_verbalized_prob_dist} or single-call first-token logprobs can validly audit conservation in closed commercial models.

Evaluating 15 base models (81 runs, 40,091 parsed contexts) alongside four OpenAI \texttt{top\_logprobs=20} models reveals a fundamental diagnostic trap: \textbf{uniformity masks inconsistency}. While uniform priors ($1/3,1/3,1/3$) are normatively justified without evidence, a per-run mean of 52.78\% across 77 verbalized runs fall into exact-or-rounded uniformity (25.02\% exact $1/3$ plus 27.76\% rounded 33/33/34; pooled $53.08\%$), mechanically saturating conditional consistency toward 1.0 ($r(H_0,C_2)=0.9172$ across 77 verbalized runs; $0.8952$ across all 81 runs). Our four contributions establish the empirical reality behind this ceiling: \textbf{(1)}~Stratifying onto non-uniform priors eliminates over half of paired sampling contrasts (14/24 inestimable), leaving 8/10 estimable wins against $K=25$ direct sampling (all 6 without Chain-of-Thought), while an \texttt{o200k\_base} cost audit shows multi-candidate verbalization is actually $4.1\times$--$4.3\times$ costlier than batched $K=25$ sampling. \textbf{(2)}~Zero-noise \texttt{Direct-48} first-token logprobs correlate closely with direct sampling ($r=0.859$--$0.969$, $3/4$ inside disattenuated CIs) and reveal only partial ratio conservation ($\beta\in[0.3389,0.6706]$). \textbf{(3)}~On testable OpenAI cells expressing non-uniform priors ($\text{spread}\ge 0.10$), stated probabilities exhibit weak observed linear alignment with revealed logprobs (descriptive $r\in[-0.222,+0.217]$). \textbf{(4)}~Elimination zeroing and ratio conservation empirically separate across models (GPT-4.1 vs.\ GPT-4o on logit readouts) and on exploratory subsets of verbalized CoT runs, while cyclic \texttt{A/B/C} readouts trigger option-letter bias \citep{zheng2024_mcq_selection_bias,pezeshkpour2024_option_order} requiring strict per-rotation evaluation.

\section{Problem Formulation and Audit Protocols}
\label{sec:setup}
Following \citet{tsujimura2026_belief_consistency}, each stimulus instantiates an ordered entity triplet $(e_1, e_2, e_3)$ from 50 triplets across 10 everyday categories ($1$ Turn-0 \emph{Prior} plus $9$ Turn-1 \emph{Posterior} contexts eliminating $e_{\text{ex}}$ via 3 Single Negation [SN] and 6 order-paired Double Affirmation [DA] prompts; $N=500$ contexts/run). Given Turn-0 distribution $P_{\text{prior}}$ and Turn-1 distribution $P_{\text{post}}$, let surviving entities $\{e_a,e_b\}=\mathcal{E}\setminus\{e_{\text{ex}}\}$ carry normalized priors $u=(u_a,u_b)$ and posteriors $v=(v_a,v_b)$ whenever denominator mass $>10^{-12}$, and ideal Bayesian posterior $P^*(e_{\text{ex}})=0, P^*(\{e_a,e_b\})=u$. We measure \textbf{elimination error} $E_{\text{zero}}=p_{\text{invalid}}=P_{\text{post}}(e_{\text{ex}})$, \textbf{conditional consistency} $\text{Consistency}_2 = 1 - \text{JSD}_2(u \,\|\, v)$ ($C_2$; $\text{Consistency}_3 = 1 - \text{JSD}_2(P^* \,\|\, P_{\text{post}})$), excess switch risk $\text{HSwitch}_{\text{Eq6}} = u_a \max(v_b-u_b,0) + u_b\max(v_a-u_a,0)$, DA order invariance $\text{OrdC} = 1 - \text{JSD}_2(P_{\text{post}}^{(a,b)} \,\|\, P_{\text{post}}^{(b,a)})$, and linear ratio-conservation slope $\beta$ from regressing $(v_a - 0.5)$ on $(u_a - 0.5)$ across \texttt{defined\_binary\_only} posteriors (normative Bayesian $\beta=1$; uniform reset $\beta=0$).

\paragraph{Act~I Multi-Arm Corpus (81 Runs) and Freezes.} We span 16 model configurations (15 base checkpoints across four families; Appendix~Table~\ref{tab:models_16}) across 7 elicitation arms: batched $K=25$ \texttt{Direct-Sample} ($C_1$: 2,000 contexts, 50,000 requested / 49,997 matched draws on 4 OpenAI non-reasoning models), single-distribution \texttt{JSON-Direct}/\texttt{JSON-CoT} ($C_2$/$C_3$), plain-text \texttt{Direct}/\texttt{Direct-CoT}, and 5-candidate MCV \texttt{MCW}/\texttt{MCW-CoT} reporting weighted ($M_W$), uniform ($M_U$), and Top-1 readouts (Appendix~Table~\ref{tab:arms_protocol}). Of 40,500 planned contexts, 40,131 unique records were collected and 40,091 parsed (99.90\%); 76/81 pass the $<2\%$ missingness gate and all 5 sub-gate open-weight runs are flagged (Appendix~Table~\ref{tab:subgate}). All CIs use triplet cluster bootstrap ($B=2{,}000$, \texttt{seed=20261107}). Under a strict historical-schema boundary, \texttt{n\_attempts} were not recorded in historical main-corpus logs, \texttt{finish\_reason} was not persisted, historical first-attempt parse rates remain unverified, and historical truncation causes remain unverified.

\paragraph{Track~A3: Zero-Noise \texttt{top\_logprobs=20} Protocol.} To separate sampling variance from intrinsic next-token preferences, we pre-registered \texttt{C0\_Logprobs\_Direct} and $3\times$-rotated \texttt{C0\_Logprobs\_ABC} across four OpenAI non-reasoning models (8 runs, 8,000 nominal calls; $100\%$ parsed), yielding first-token Shannon entropy $H_{\text{tok}}$ \citep{firsttokenentropy2025_psycholinguistic}. Under \texttt{o200k\_base} tokenization, 48/50 triplets are collision-free (\texttt{Direct-48}: all 480/480 items/model pass the frozen per-item quality gate requiring structural validity (non-empty $\le 20$ unique finite \texttt{top\_logprobs} entries $\le 10^{-6}$, total top-20 mass $\le 1.0001$), captured target mass $\ge 0.80$, tail residual $\le 0.05$, unmapped top-20 mass $\le 0.15$, and ambiguous mass $\le 0.005$; per-model means achieve captured mass $0.999882$--$0.999997$ [min $0.981811$ on GPT-4o-mini], tail residual $10^{-6}$--$1.2\times 10^{-5}$ [max $0.000267$ on GPT-4.1-mini], ambiguous mass $=0$, and case-sensitive first-token sensitivity $\text{JSD}=0.0000$~bits; Appendix~Table~\ref{tab:a3_quality_audit}).

\section{Uniformity Ceiling Masks Evaluation Power}
\label{sec:uniformity}
\begin{figure*}[t]
\centering
\includegraphics[width=\textwidth]{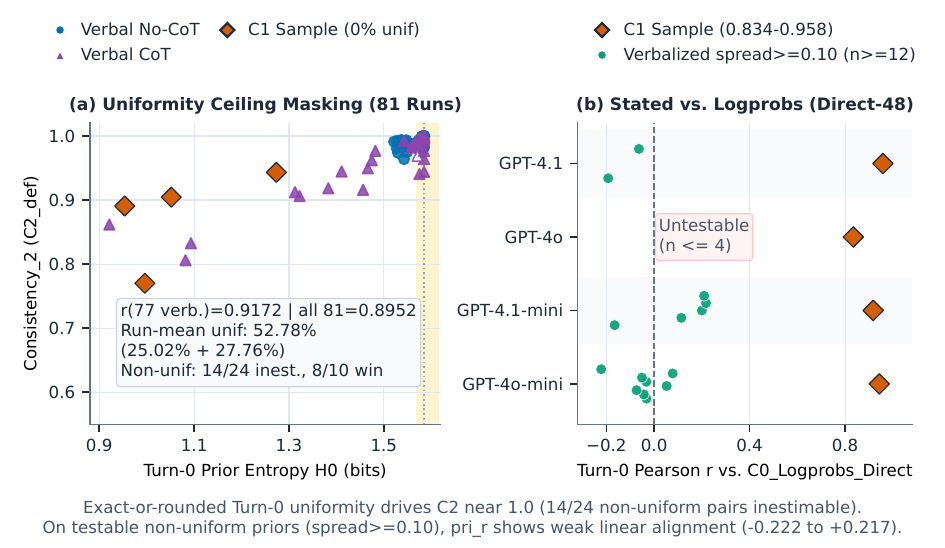}
\caption{(a) Turn-0 entropy $H_0$ vs.\ $\text{Consistency}_2$ across all 81 Act~I runs: a per-run mean of 52.78\% across 77 verbalized runs show exact-or-rounded uniformity (25.02\% exact $1/3$ plus 27.76\% rounded 33/33/34; $H_0\ge 1.57$~bits in 72.57\%, yellow zone), inflating $C_2$ toward 1.0 ($r=0.9172$ across 77 verbalized runs; $0.8952$ across all 81 runs). (b) On \texttt{Direct-48}, $C_1$ priors correlate strongly with \texttt{C0\_Logprobs\_Direct} ($r=0.834$--$0.958$), whereas non-uniform verbalized arms ($\text{spread}\ge 0.10, n\ge 12$) show weak descriptive correlations ($r\in[-0.222,+0.217]$); GPT-4o has $n\le 4$ non-uniform triplets (untestable).}
\label{fig:uniformity}
\end{figure*}

\begin{table}[t]
\centering
\scriptsize
\setlength{\tabcolsep}{2.4pt}
\resizebox{\columnwidth}{!}{%
\begin{tabular}{lrrrrr}
\toprule
Arm & Runs & $\bar{H}_0$ & Exact/33-34 Unif. & $\text{Spread}\le 0.10$ & $H_0\ge 1.57$ \\
\midrule
Direct-Sample & 4 & 1.0688 & 0.0\% & 1.0\% & 1.0\% \\
JSON-Direct & 16 & 1.5762 & 79.4\% & 86.4\% & 86.4\% \\
JSON-CoT & 16 & 1.4768 & 73.4\% & 75.0\% & 75.0\% \\
Direct & 13 & 1.5643 & 66.7\% & 69.5\% & 69.5\% \\
Direct-CoT & 8 & 1.5113 & 80.5\% & 81.0\% & 81.0\% \\
MCW & 12 & 1.5560 & 2.8\% & 50.8\% & 55.3\% \\
MCW-CoT & 12 & 1.4639 & 6.2\% & 64.3\% & 66.0\% \\
\midrule
All 77 Verbalized & 77 & --- & 52.78\% & 71.61\% & 72.57\% \\
\bottomrule
\end{tabular}%
}
\caption{Turn-0 prior uniformity across all 81 runs. The per-run mean across 77 verbalized runs is 52.78\% exact-or-rounded uniformity (25.02\% exact $1/3$ plus 27.76\% rounded 33/33/34; pooled Turn-0 priors $2{,}024/3{,}813=53.08\%$), inflating consistency ($r(H_0, C_2)=0.9172$ over 77 verbalized runs; $0.8952$ over all 81 runs).}
\label{tab:uniformity_81}
\end{table}

\paragraph{The Diagnostic Trap of Uniformity.} Naive unstratified pairing makes single-call verbalization appear to beat $K=25$ \texttt{Direct-Sample} on 23/24 OpenAI contrasts, with \citet{vul2008crowd,herzog2009wisdom}-style averaging nominally leading. However, Table~\ref{tab:uniformity_81} and Figure~\ref{fig:uniformity}a expose the confound: when a model outputs $(1/3,1/3,1/3)$ or $(33,33,34)$ at Turn~0 and $(50,50)$ after elimination, $C_2$ hits $0.99997$--$1.00000$ regardless of whether the model tracks probability ratios. Across the 77 verbalized runs, a per-run mean of 52.78\% fall into exact-or-rounded uniformity (25.02\% exact $1/3$ plus 27.76\% rounded 33/33/34; pooled Turn-0 priors $2{,}024/3{,}813=53.08\%$; per-run mean 72.57\% satisfy $H_0\ge 1.57$~bits) compared with 0.0\% under $C_1$, inducing $r(H_0, C_2)=0.9172$ across the 77 verbalized runs ($r=0.8952$ across all 81 runs) and within-model $r=0.9383$ (24/24 sign concordance).

\paragraph{Informative-Subset Survival and Real Cost.} Restricting the 24 OpenAI contrasts to triplets where the verbalized prior breaks symmetry ($\text{spread}\ge 0.10$) with sufficient power ($n_{\text{clusters}}\ge 5$) renders 8+6=14/24 contrasts inestimable. Among the 10 estimable contrasts, verbalized arms win 8/10 (no-CoT 6/6; CoT 2 wins, 2 losses, both GPT-4o-mini). Under 10-category cluster bootstrap sensitivity, \texttt{MCW-CoT}$-$\texttt{MCW} exhibits 0 sign flips. Crucially, an exact \texttt{o200k\_base} token audit (Appendix~Table~\ref{tab:cost_o200k}) refutes motivating verbalization via ``5,000$\times$ sampling savings'': under batched $n=25$ prompting at $K=25$, \texttt{MCW-CoT} actually costs 4.1$\times$--4.3$\times$ ($4.06\times$--$4.33\times$) \emph{more} than \texttt{Direct-Sample}, while extrapolated batched $N=5{,}000$ ($n=128$) costs 34.3$\times$--36.8$\times$ (\texttt{MCW-CoT}) or 154.0$\times$--159.0$\times$ (\texttt{JSON-Direct}).

\section{Logprobs Reveal Partial Conservation, Weak Alignment, and Dissociation}
\label{sec:logprobs}
\begin{figure*}[t]
\centering
\includegraphics[width=\textwidth]{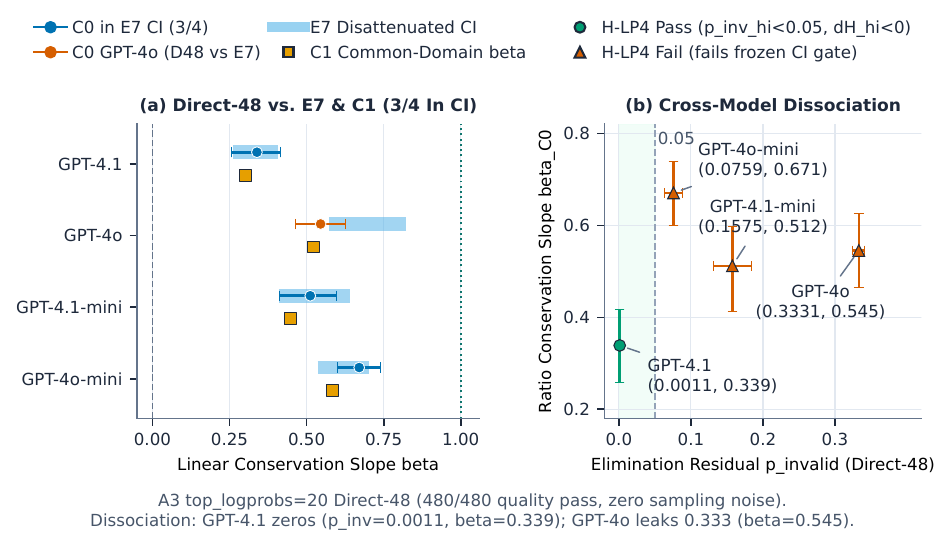}
\caption{Zero-noise \texttt{C0\_Logprobs\_Direct} (\texttt{Direct-48}). (a) Logprobs slope $\beta_{C0}$ falls inside disattenuated C1 E7 CIs on 3/4 models and tracks common-domain $\beta_{C1}$. (b) Cross-model bidirectional dissociation: GPT-4.1 passes H-LP4 ($p_{\text{invalid}}=0.0011$) with low $\beta_{C0}=0.3389$, whereas GPT-4o retains $\beta_{C0}=0.5454$ while leaking $p_{\text{invalid}}=0.3331$.}
\label{fig:dissociation}
\end{figure*}

\begin{table*}[t]
\centering
\tiny
\renewcommand{\arraystretch}{0.88}
\setlength{\tabcolsep}{2.5pt}
\begin{tabular}{llcccccccc}
\toprule
Model & $\beta_{C0}$ [95\% CI] & E7 CI & In E7 & $r(C_0, C_1)$ ($r_0$) & $\Delta\beta_{C0-C1}$ [95\% CI] & $C_2$ & $p_{\text{invalid}}$ & $\Delta H_{\text{tok}}$ & H-LP4 \\
\midrule
GPT-4.1 & 0.3389 [0.257,0.416] & [0.261,0.406] & True & 0.969 (0.958) & +0.038 [-0.008,+0.083] & 0.7863 & 0.0011 & -0.6325 & Pass \\
GPT-4o & 0.5454 [0.465,0.625] & [0.573,0.822] & False & 0.859 (0.834) & +0.024 [-0.070,+0.125] & 0.9612 & 0.3331 & +0.0140 & Fail \\
GPT-4.1-mini & 0.5119 [0.413,0.598] & [0.410,0.640] & True & 0.882 (0.918) & +0.061 [-0.005,+0.124] & 0.9312 & 0.1575 & -0.0917 & Fail \\
GPT-4o-mini & 0.6706 [0.600,0.739] & [0.536,0.702] & True & 0.952 (0.943) & +0.088 [+0.033,+0.143] & 0.9226 & 0.0759 & -0.2442 & Fail \\
\bottomrule
\end{tabular}
\caption{\texttt{C0\_Logprobs\_Direct} (\texttt{Direct-48}, 480/480 quality pass). Zero-noise logit slopes match disattenuated C1 bounds on 3/4 models (H-LP1; GPT-4o \texttt{Direct-50} post-hoc sensitivity is $0.6177$) and reveal cross-model bidirectional dissociation between GPT-4.1 ($p_{\text{invalid}}=0.0011, \beta=0.3389$) and GPT-4o ($p_{\text{invalid}}=0.3331, \beta=0.5454$).}
\label{tab:a3_direct_hlp1_hlp4}
\end{table*}

\begin{table*}[t]
\centering
\tiny
\renewcommand{\arraystretch}{0.88}
\setlength{\tabcolsep}{2.8pt}
\begin{tabular}{lccccccc}
\toprule
Model & Direct & Direct-CoT & MCW & MCU & MCW-CoT & C2 & C3 \\
\midrule
GPT-4.1 & 0.161 (3/untest.) & 0.166 (0/---) & 0.165 (45/-0.192) & 0.165 (20/-0.064) & 0.158 (2/untest.) & 0.160 (0/---) & 0.201 (0/---) \\
GPT-4o & 0.136 (4/untest.) & 0.220 (0/---) & 0.111 (2/untest.) & 0.111 (2/untest.) & 0.207 (2/untest.) & 0.210 (1/untest.) & 0.202 (0/---) \\
GPT-4.1-mini & 0.165 (22/-0.165) & 0.155 (0/---) & 0.188 (29/+0.114) & 0.184 (27/+0.200) & 0.162 (14/+0.217) & 0.177 (0/---) & 0.159 (0/---) \\
GPT-4o-mini & 0.216 (48/-0.032) & 0.184 (35/-0.043) & 0.203 (31/-0.074) & 0.206 (39/+0.052) & 0.189 (48/-0.032) & 0.194 (47/+0.078) & 0.204 (15/-0.222) \\
\bottomrule
\end{tabular}
\caption{H-LP2 divergence and descriptive stated-vs.-revealed prior correlations on \texttt{Direct-48}. Each cell shows \texttt{raw JSD ($n$/pri\_r)} where $n$ counts triplets with verbalized prior $\text{spread}\ge 0.10$. Across all testable OpenAI cells ($n\ge 12$), \texttt{pri\_r} stays near zero (weak linear alignment without formal equivalence tests); GPT-4o has $n\le 4$ non-uniform triplets across all arms (untestable). Note \texttt{MCU-CoT} mirrors \texttt{MCW-CoT} (all 8 arms pass $\text{JSD}_{lo}>0.0283$).}
\label{tab:hlp2_stratified}
\end{table*}

\paragraph{Partial Ratio Conservation Without Sampling Noise (H-LP1).} If imperfect conservation under $C_1$ stemmed merely from $K=25$ multinomial noise, exact single-call next-token logprobs should approach $\beta=1$. Instead, Table~\ref{tab:a3_direct_hlp1_hlp4} and Figure~\ref{fig:dissociation}a show only partial conservation across all four OpenAI models: $\beta_{C0}$ equals 0.3389 (GPT-4.1), 0.5119 (GPT-4.1-mini), 0.6706 (GPT-4o-mini), and 0.5454 (GPT-4o; bounded well below 1.0 and above 0.0). Three of four models fall inside their pre-registered Spearman--Brown disattenuated C1 intervals (\texttt{E7}; GPT-4o lies slightly below $[0.573,0.822]$ on \texttt{Direct-48}, reaching 0.6177 only on post-hoc sensitivity \texttt{Direct-50}). Item-level correlations with $C_1$ are high ($r=0.859$--$0.969$; Turn-0 $r_0=0.834$--$0.958$), paired $\Delta\beta$ is consistently positive but significant only on GPT-4o-mini (+0.088), and GPT-4o reproduces its invalid-option leakage at the logit layer (0.3318 vs.\ $C_1$ 0.3291).

\paragraph{Weak Stated--Revealed Linear Alignment Under Non-Uniform Stratification (H-LP2).} Across all 32 verbalized-vs.-logprob contrasts (Table~\ref{tab:hlp2_stratified}), raw JSD ranges from 0.1108 to 0.2200~bits (all 32/32 \texttt{CI95\_lo}$>0.0283$, consistent with distributional elicitation format sensitivity \citep{distalign2025_meister_hashimoto} and decoding-calibration gaps \citep{samplingmore2026_calibration_bottleneck}). Crucially, we scope Turn-0 linear alignment strictly to testable OpenAI cells with non-uniform verbalized priors ($\text{spread}\ge 0.10$): on GPT-4o-mini (all 8 arms, $n=15$--$48$), descriptive Pearson \texttt{pri\_r} spans $[-0.222, +0.078]$; on GPT-4.1-mini (5 testable arms, $n=12$--$29$), $[-0.165, +0.217]$; and on GPT-4.1 \texttt{MCW} ($n=45$), -0.192 (\texttt{MCU} $n=20, -0.064$). Because cluster bootstrap CIs cover all-context JSD rather than these small stratified cells ($n=12$--$48$) and no formal equivalence test was run for $r=0$, we report weak observed linear alignment rather than statistical orthogonality---contrasting with the positive stated--internal coupling reported by \citet{coupledprob2026_verbal_internal} in synthetic controlled settings, a divergence that may reflect uninformative priors or first-token readout differences \citep{scored_vs_generated2026_readouts}. By contrast, GPT-4o has $n\le 4$ non-uniform triplets across all 8 arms, so its raw JSD is driven by uniform stated priors contrasting with peaked logit priors and cannot independently test alignment.

\paragraph{Bidirectional Cross-Model Dissociation and H-LP4.} Zero-noise \texttt{Direct-48} demonstrates that elimination rule adherence ($p_{\text{invalid}}$) and conditional ratio conservation ($\beta$) separate empirically across models (Figure~\ref{fig:dissociation}b): GPT-4.1 enforces near-perfect elimination (0.0011, $\Delta H=-0.6325$~bits; H-LP4 Pass) yet exhibits the strongest surviving distortion ($\beta=0.3389$), whereas GPT-4o retains higher conservation (0.5454, non-overlapping CI) while leaking a third of mass onto eliminated entities (0.3331, $\Delta H=+0.0140$; H-LP4 Fail). Underlying attention or working-memory mechanisms driving this dissociation remain \textbf{[Unverified Hypothesis]}.

\section{Measurement and CoT Boundaries}
\label{sec:boundaries}
\begin{figure*}[t]
\centering
\includegraphics[width=\textwidth]{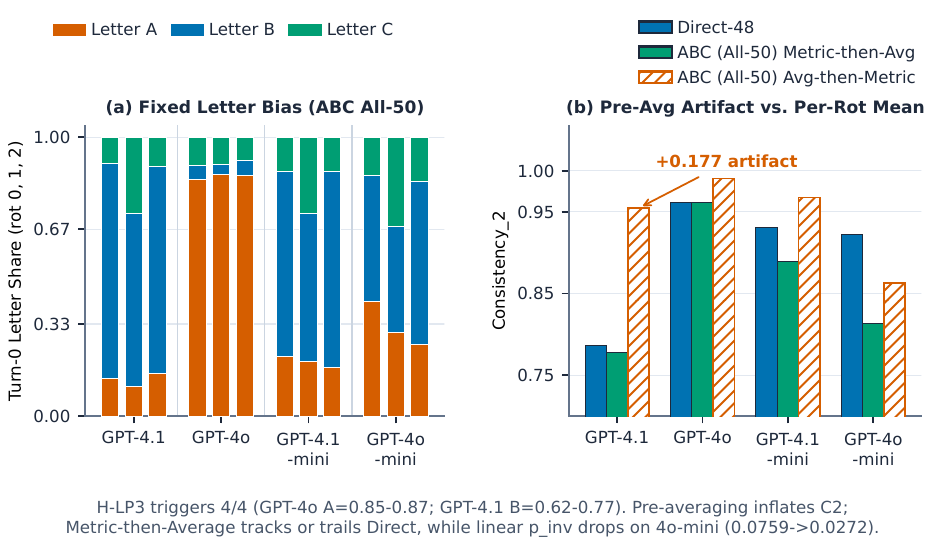}
\caption{MCQA letter-bias boundary in \texttt{C0\_Logprobs\_ABC} (\texttt{All-50}). (a) Turn-0 letter shares across rotations \{0,1,2\} show strong fixed slot preferences (H-LP3 triggers 4/4). (b) Computing consistency per rotation (\texttt{ABC All-50 Metric-then-Avg}) aligns with \texttt{Direct-48}; pre-averaging across rotations recreates the uniformity ceiling (+0.177 artifact on GPT-4.1).}
\label{fig:abc}
\end{figure*}

\begin{figure*}[t]
\centering
\includegraphics[width=\textwidth]{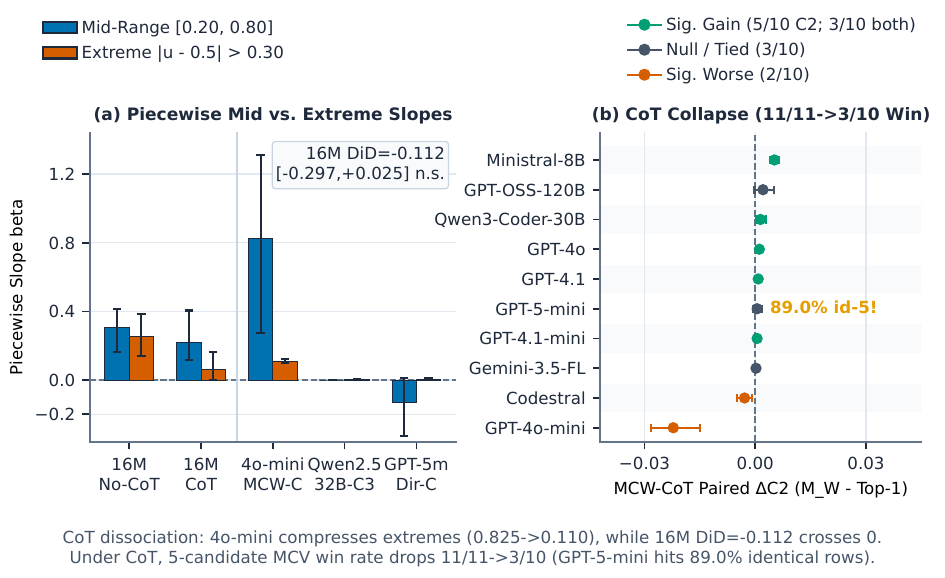}
\caption{Exploratory subset CoT dissociation and MCV collapse (Act~I). (a) GPT-4o-mini \texttt{MCW-CoT} conserves mid-range ratios ($\beta=0.825$) while compressing extremes ($\beta=0.110$), and Qwen2.5-32B/GPT-5-mini reset toward uniform, yet 16-model DiD ($-0.112$) is unestablished. (b) Within-call five-candidate advantage ($M_W>\text{Top-1}$) collapses from 11/11 without CoT to 3/10 under CoT (GPT-5-mini hits 89.00\% identical 5-row responses).}
\label{fig:cot}
\end{figure*}

\begin{table*}[t]
\centering
\tiny
\renewcommand{\arraystretch}{0.88}
\setlength{\tabcolsep}{2.4pt}
\begin{tabular}{llcccccccc}
\toprule
Model & Dom.\ Letter (r0/r1/r2) & Rot $C_2$ (r0/r1/r2) & ABC $C_2$ & ABC $\beta$ & ABC $p_{\text{inv}}$ & Dir $C_2$ & Dir $\beta$ & Dir $p_{\text{inv}}$ & Pre-Avg $C_2$* \\
\midrule
GPT-4.1 & B (0.772/0.621/0.741) & 0.803/0.743/0.786 & 0.7775 & 0.2685 & 0.0159 & 0.7863 & 0.3389 & 0.0011 & 0.9543 \\
GPT-4o & A (0.847/0.867/0.863) & 0.961/0.963/0.959 & 0.9609 & 0.7964 & 0.2799 & 0.9612 & 0.5454 & 0.3331 & 0.9907 \\
GPT-4.1-mini & B (0.660/0.529/0.701) & 0.876/0.910/0.880 & 0.8890 & 0.4394 & 0.1658 & 0.9312 & 0.5119 & 0.1575 & 0.9674 \\
GPT-4o-mini & B (0.450/0.381/0.586) & 0.818/0.816/0.805 & 0.8132 & 0.4542 & 0.0272 & 0.9226 & 0.6706 & 0.0759 & 0.8628 \\
\bottomrule
\end{tabular}
\caption{\texttt{C0\_Logprobs\_ABC} (\texttt{All-50}) evaluated strictly by \textbf{Metric-then-Average} across rotations \{0,1,2\} vs.\ \texttt{Direct-48}. All 4 models exhibit fixed letter bias (H-LP3). Pre-averaging probabilities (*last column) artificially flattens sharp biases into uniform priors; on GPT-4o, ABC remains letter-A dominated ($H_0\approx 0.62$~bits), so ABC $\beta=0.7964$ must not be over-interpreted. Linear $p_{\text{invalid}}$ drops sharply on GPT-4o-mini ($0.0759 \to 0.0272$).}
\label{tab:abc_per_rotation}
\end{table*}

\paragraph{MCQA Letter-Bias Artifact and Metric-then-Average Requirement (H-LP3).} Switching from entity names to cyclic \texttt{A/B/C} option labels (\texttt{All-50}) triggers H-LP3 on all 4/4 OpenAI models (Figure~\ref{fig:abc}a, Table~\ref{tab:abc_per_rotation}), reproducing fixed option-ID selection bias \citep{zheng2024_mcq_selection_bias,pezeshkpour2024_option_order}: GPT-4o favors \texttt{A} ($0.847$--$0.867$) while GPT-4.1 favors \texttt{B} ($0.621$--$0.772$). Crucially, averaging rotated probabilities \emph{before} computing non-linear consistency blends skewed letter biases into flat Turn-0 priors---recreating the uniformity ceiling artificially (e.g., GPT-4.1 jumps from per-rotation mean $C_2=0.7775$ to pre-averaged 0.9543; Figure~\ref{fig:abc}b). Under proper \textbf{Metric-then-Average} evaluation, \texttt{ABC (All-50)} matches or trails \texttt{Direct-48}, and we explicitly caution against over-interpreting GPT-4o's per-rotation $\beta=0.7964$ because its Turn-0 priors remain letter-A dominated ($H_0\approx 0.62$~bits). Because $p_{\text{invalid}}$ is linear across rotations, however, closed-set \texttt{A/B/C} genuinely reduces elimination leakage on GPT-4o-mini (from 0.0759 to 0.0272, passing H-LP4 on \texttt{ABC}).

\paragraph{Exploratory CoT Dissociation and MCV Collapse (Act~I).} Adding 1-sentence CoT in verbalized arms triggers a similar elimination-vs.-conservation trade-off on subsets of models: comparing \texttt{MCW-CoT} vs.\ \texttt{JSON-CoT}, $p_{\text{invalid}}$ drops on 6/12 models and rises on 6/12; comparing same-format pairs, CoT significantly lowers $C_2$ on 4/10 gate-passing \texttt{MCW} runs and 4/8 \texttt{Direct} runs. Exploratory inspection finds 6 CoT runs across four families exhibiting low $p_{\text{invalid}}$ ($<0.08$) alongside degraded $C_2$ ($<0.92$), separating into \emph{uniform reset} (Qwen2.5-32B $C_3$ mid-range $\beta=0.000$; GPT-5-mini \texttt{Direct-CoT} $\beta=-0.129$) and \emph{extreme-ratio compression} (GPT-4o-mini \texttt{MCW-CoT} drops from mid-range $\beta_{\text{mid}}=0.825$ to extreme $\beta_{\text{ext}}=0.110$; Figure~\ref{fig:cot}a). However, because no-CoT extreme priors are sparse ($n=54$ items across 5 models), the 16-model $\text{CoT}\times\text{extreme}$ DiD (-0.112 [$ -0.297, +0.025$]) is not established across models. Meanwhile, CoT undermines five-candidate MCV diversity: $M_W > \text{Top-1}$ dual-metric wins drop from 11/11 without CoT to 3/10 with CoT (2/10 significantly worse), and pooled 5-row identical collapse across all accepted MCV responses (12 runs/arm) rises from 16/5,784 (0.28\%; gate-passing 0.29\%) to 463/5,895 (7.85\%; gate-passing 9.24\%; GPT-5-mini 89.00\%; Appendix~Table~\ref{tab:mcv_24}). Whether Turn-1 prior restatement can restore $\beta\to 1$ remains \textbf{[Unverified Hypothesis]}.

\section{Discussion, Related Work, and Boundaries}
\label{sec:discussion}
\paragraph{Verbalized vs.\ Internal Probabilities and Belief Revision.} Prior work shows that verbalized confidence diverges from token probabilities \citep{tian2023just,xiong2024llms,linearverbal2025_uncertainty_calib} and that prompting formats shape readouts \citep{verbalized_sampling_core,vpd2025_verbalized_prob_dist,coupledprob2026_verbal_internal,scored_vs_generated2026_readouts}. Our stratified H-LP2 test extends this finding to uninformative elimination: even after filtering out uniform responses, non-uniform verbalized Turn-0 distributions exhibit weak observed linear alignment with noise-free logit choice tendencies ($r\in[-0.222,+0.217]$). In sequential reasoning and belief tracking \citep{wilie2024belief,coinflips2025_bayesian_llms,evidencetobelief2025_bayesian_epistemology,xu2026_belieftrack,yang2026_context_conflict}, our logprob results clarify that failures cannot be reduced solely to finite-sample Monte Carlo error.

\paragraph{Cross-Task MCV Boundaries (Zero-API Diagnostics).} Because uninformative elimination uses no objective ground truth, we cross-check MCV behavior in two informative tasks strictly as external boundary references (avoiding construct conflation). First, on defeasible NLI paired repeat calls ($M=300$ pairs, 60 clusters) cancelling both item variance and slot ordering gradients, 5 within-call MCV candidates exhibit substantial correlated co-drift: $N_{\text{eff,cross-call}}=2.2525$ [$1.904, 2.880$] (strictly below 5 across all 3 models, range $1.213$--$2.376$; $\hat{\rho}_{\text{call-shift}}=+0.3049$). Second, on normative Bayesian updating tasks, MCV reduces candidate MSE by 20.9\% ($\text{MSE}(M_U)/\overline{\text{MSE}}_{\text{cand}}=0.791$, unharmed by ascending ordering, $p=0.519$), while non-MCV single-estimate prompting already exhibits the same log-odds compression ($\gamma=0.573$ vs.\ MCV $\Delta\gamma=+0.0003, p=0.982$), distinguishing base-rate neglect in informative tasks from uninformative ratio distortion.

\section{Conclusion}
\label{sec:conclusion}
Auditing multi-turn belief conservation through verbalized probabilities alone is confounded by exact-or-rounded Turn-0 uniformity (per-run mean $52.78\%$ across 77 verbalized runs: $25.02\%$ exact $1/3$ plus $27.76\%$ rounded $33/33/34$; pooled $53.08\%$), which drives consistency metrics toward 1.0 while leaving stated priors weakly aligned with underlying logit propensities on testable non-uniform cells. Noise-free first-token \texttt{top\_logprobs=20} baselines refute finite-sampling noise as the sole culprit ($\beta\in[0.3389,0.6706]$) and demonstrate across noise-free logprobs---and exploratorily on subsets of models under CoT---that invalid-option elimination and surviving-ratio conservation are empirically separable failure modes, while cyclic \texttt{A/B/C} readouts (\texttt{All-50}) demand per-rotation metrics to prevent distribution-averaging artifacts.

\clearpage
\section*{Limitations}
First, noise-free \texttt{top\_logprobs=20} is available only on the four OpenAI non-reasoning models; open-weight and reasoning models remain tested via Act~I verbalized arms without direct logit baselines. Second, on \texttt{Direct-48}, GPT-4o produces $n\le 4$ non-uniform verbalized triplets across all 8 arms, preventing an independent alignment test on that checkpoint, and GPT-4o's \texttt{ABC} per-rotation slope ($\beta=0.7964$) must not be over-interpreted due to letter-A dominance ($H_0\approx 0.62$~bits); moreover, stratified \texttt{pri\_r} estimates on testable cells ($n=12$--$48$) are descriptive rather than formal equivalence tests. Third, five Act~I open-weight runs fall below the $<2\%$ missingness gate (Appendix~Table~\ref{tab:subgate}), and the 16-model $\text{CoT}\times\text{extreme}$ DiD ($-0.112$) remains unestablished due to sparse no-CoT extreme priors ($n=54$). Fourth, in historical Act~I logs, \texttt{n\_attempts} were not recorded, \texttt{finish\_reason} was not persisted, historical first-attempt parse rates remain unverified, and historical truncation causes remain unverified. Fifth, any mechanistic explanations involving attention drift, stateless working memory, or Turn-1 restatement remedies remain \textbf{[Unverified Hypothesis]}. Sixth, \texttt{C0\_Logprobs\_Direct} measures first-token conditional probabilities rather than full multi-token entity string likelihoods (94/150 entity labels span multiple \texttt{o200k\_base} tokens), partially mitigated by high agreement with multi-token $C_1$ sampling ($r=0.859$--$0.969$). Seventh, all stimuli use English-only prompts over 50 synthetic triplets from 10 everyday categories.

\section*{Ethics Statement}
All stimuli use synthetic, benign three-entity everyday categories (e.g., animals, cities, foods) containing no PII or human-subject data. Exposing where elimination compliance masks surviving-ratio drift or letter bias supports safer calibration auditing.

\bibliography{references}

\clearpage
\appendix
\section{Experimental Setup, Models, and Token-Cost Audit}
\label{app:setup}
Tables~\ref{tab:models_16}--\ref{tab:cost_o200k} provide complete model metadata, sub-gate completeness disclosures ($<491/500$ parsed), canonical arm mappings, and \texttt{o200k\_base} USD cost ratios across 500 contexts.

\begin{table}[t]
\centering
\tiny
\renewcommand{\arraystretch}{0.84}
\setlength{\tabcolsep}{2.0pt}
\resizebox{\columnwidth}{!}{%
\begin{tabular}{lllr}
\toprule
Model Configuration ID & Academic Display Name & Family & Act I Runs \\
\midrule
\texttt{openai:gpt-4.1} & GPT-4.1 & Closed Flagship & 7 \\
\texttt{openai:gpt-4o} & GPT-4o & Closed Flagship & 7 \\
\texttt{openai:gpt-4.1-mini} & GPT-4.1-mini & Closed Commercial & 7 \\
\texttt{openai:gpt-4o-mini} & GPT-4o-mini & Closed Commercial & 7 \\
\texttt{aistudio:gemini-3.5-flash-lite} & Gemini-3.5-FL & Closed Commercial & 6 \\
\texttt{openai:gpt-5-mini} & GPT-5-mini & Reasoning / Thinking & 6 \\
\texttt{groq:gpt-oss-120b} & GPT-OSS-120B & Reasoning / Thinking & 5 \\
\texttt{sf:qwen3-32b-think} & Qwen3-32B-Think & Reasoning / Thinking & 2 \\
\texttt{aistudio:gemma-4-31b-it} & Gemma-4-31B & General Open-Weight & 5 \\
\texttt{sf:qwen3-32b} & Qwen3-32B & General Open-Weight & 3 \\
\texttt{sf:qwen3-8b} & Qwen3-8B & General Open-Weight & 2 \\
\texttt{sf:qwen2.5-32b} & Qwen2.5-32B & General Open-Weight & 2 \\
\texttt{sf:qwen2.5-7b} & Qwen2.5-7B & General Open-Weight & 5 \\
\texttt{mistral:ministral-8b} & Ministral-8B & General Open-Weight & 6 \\
\texttt{sf:qwen3-coder-30b} & Qwen3-Coder-30B & Coder Specialized & 5 \\
\texttt{mistral:codestral-latest} & Codestral & Coder Specialized & 6 \\
\bottomrule
\end{tabular}%
}
\caption{All 16 model configurations (15 base checkpoints; \texttt{sf:qwen3-32b} in non-thinking and thinking modes) summing to 81 Act I runs.}
\label{tab:models_16}
\end{table}

\begin{table}[t]
\centering
\scriptsize
\setlength{\tabcolsep}{2.2pt}
\resizebox{\columnwidth}{!}{%
\begin{tabular}{lrrrrr}
\toprule
Model \& Arm & Recorded & Parsed & Planned & Missing & Missing \% \\
\midrule
Gemma-4-31B (MCW) & 295 & 295 & 500 & 205 & 41.0\% \\
Gemma-4-31B (MCW-CoT) & 411 & 411 & 500 & 89 & 17.8\% \\
Qwen3-32B (Direct) & 458 & 451 & 500 & 49 & 9.8\% \\
Qwen3-8B (JSON-CoT) & 467 & 467 & 500 & 33 & 6.6\% \\
Qwen2.5-7B (MCW-CoT) & 500 & 486 & 500 & 14 & 2.8\% \\
\bottomrule
\end{tabular}%
}
\caption{All five Act I runs below the $<2\%$ completeness gate ($<491/500$ parsed); the other 76/81 runs pass.}
\label{tab:subgate}
\end{table}

\begin{table*}[t]
\centering
\tiny
\renewcommand{\arraystretch}{0.86}
\setlength{\tabcolsep}{4.0pt}
\begin{tabular}{lll}
\toprule
Repo Arm ID & Paper Method Name & Prompt \& Estimator Specification \\
\midrule
\texttt{C1\_Direct\_Sample} & Direct-Sample & Batched $K=25$ direct choice sampling ($n=25$, $\tau=1.0$) \\
\texttt{C2\_VS\_Multi} & JSON-Direct & Single-distribution JSON ($\tau=0.0$/retry $0.2$; omitted on GPT-5-mini) \\
\texttt{C3\_VS\_CoT} & JSON-CoT & 1-sentence CoT + JSON \texttt{eliminated} slot ($\tau=0.0$/retry $0.2$; omitted on GPT-5-mini) \\
\texttt{JOINT\_DIRECT} & Direct & Plain-text 3-line \texttt{Statement 1..3: NN\%} ($\tau=0.0$/retry $0.2$; omitted on GPT-5-mini) \\
\texttt{JOINT\_DIRECT\_COT} & Direct-CoT & 1-sentence elimination CoT + 3-line \texttt{Direct} tail \\
\texttt{JOINT\_MULTI} & MCU ($M_U$) / MCW ($M_W$) / Top-1 & Canonical 5-candidate \texttt{Estimate 1..5: S1..S3 | Weight: W} \\
\texttt{JOINT\_MULTI\_COT} & MCU-CoT / MCW-CoT & 1-sentence elimination CoT + 5-candidate MCV tail \\
\texttt{C0\_Logprobs\_Direct} & Logprobs-Direct & Zero-noise 1st-token \texttt{top\_logprobs=20} ($n=1, \max\_tok=1, \tau=1.0$) on 4 OpenAI models \\
\texttt{C0\_Logprobs\_ABC} & Logprobs-ABC-Cyclic & 3$\times$ cyclic option rotations \texttt{\{0,1,2\}} reading \texttt{A/B/C} first-token logprobs \\
\bottomrule
\end{tabular}
\caption{Canonical mapping between repository arm IDs, verbalized Multi-Candidate Verbalization (MCV) formats, and \texttt{top\_logprobs=20} arms.}
\label{tab:arms_protocol}
\end{table*}

\begin{table*}[t]
\centering
\scriptsize
\setlength{\tabcolsep}{4.0pt}
\begin{tabular}{lrrrrrr}
\toprule
Model & $C_1$ ($K=25$ Batch) & MCW-CoT & MCW-CoT / $C_1$ & $N=5{,}000$ / MCW-CoT & $N=5{,}000$ / JSON-Dir & MCW-CoT / Logprobs \\
\midrule
GPT-4.1 & \$0.2478 & \$1.0719 & 4.33$\times$ & 34.3$\times$ & 154.5$\times$ & 12.33$\times$ \\
GPT-4o & \$0.3116 & \$1.2896 & 4.14$\times$ & 35.9$\times$ & 155.8$\times$ & 11.86$\times$ \\
GPT-4.1-mini & \$0.0494 & \$0.2100 & 4.25$\times$ & 34.8$\times$ & 154.0$\times$ & 12.08$\times$ \\
GPT-4o-mini & \$0.0190 & \$0.0771 & 4.06$\times$ & 36.8$\times$ & 159.0$\times$ & 11.79$\times$ \\
\bottomrule
\end{tabular}
\caption{Actual \texttt{o200k\_base} API USD costs and cost ratios (500 contexts). At $K=25$ batched ($n=25$), \texttt{MCW-CoT} is $4.1\times$--$4.3\times$ ($4.06\times$--$4.33\times$) \emph{more} expensive than $C_1$, and extrapolated $N=5{,}000$ batched ($n=128$) is $34.3\times$--$36.8\times$ (\texttt{MCW-CoT}) or $154.0\times$--$159.0\times$ (\texttt{JSON-Direct}), refuting naive $5{,}000\times$ claims.}
\label{tab:cost_o200k}
\end{table*}

\section{Complete 81-Run Act~I Master Table}
\label{app:master}
Table~\ref{tab:master_81} reports complete defined-domain consistency, elimination residual, order invariance, and prior entropy diagnostics across all 81 Act~I runs.

\begin{table*}[!htbp]
\centering
\tiny
\renewcommand{\arraystretch}{0.88}
\setlength{\tabcolsep}{2.4pt}
\begin{tabular}{lllrrrrrrr}
\toprule
Model & Arm & Parsed/Rec & C2\_def [95\% CI] & C3\_def [95\% CI] & $p_{\text{invalid}}$ & HSw\_def & OrdC & $H_0$ & $\text{LM}_0$ \\
\midrule
GPT-4.1 & Direct-Sample & 500/500 & 0.7701 [0.7472,0.7925] & 0.7687 [0.7457,0.7907] & 0.0029 & 0.2851 & 0.5129 & 0.9962 & 0.260 \\
GPT-4.1 & JSON-Direct & 500/500 & 1.0000 [1.0000,1.0000] & 1.0000 [1.0000,1.0000] & 0.0000 & 0.0025 & 1.0000 & 1.5848 & 0.000 \\
GPT-4.1 & JSON-CoT & 500/500 & 1.0000 [1.0000,1.0000] & 0.9454 [0.9335,0.9567] & 0.0953 & 0.0022 & 0.9392 & 1.5848 & 0.000 \\
GPT-4.1 & Direct & 500/500 & 0.9995 [0.9988,1.0000] & 0.9986 [0.9975,0.9995] & 0.0017 & 0.0037 & 0.9995 & 1.5827 & 0.000 \\
GPT-4.1 & Direct-CoT & 500/500 & 0.9993 [0.9979,1.0000] & 0.9924 [0.9884,0.9959] & 0.0121 & 0.0006 & 0.9812 & 1.5850 & 0.000 \\
GPT-4.1 & MCW & 500/500 & 0.9924 [0.9908,0.9937] & 0.9834 [0.9812,0.9856] & 0.0174 & 0.0462 & 0.9973 & 1.5283 & 0.000 \\
GPT-4.1 & MCW-CoT & 500/500 & 0.9986 [0.9983,0.9989] & 0.9967 [0.9951,0.9981] & 0.0034 & 0.0144 & 0.9954 & 1.5830 & 0.000 \\
GPT-4o & Direct-Sample & 500/500 & 0.9433 [0.9338,0.9518] & 0.7497 [0.7406,0.7586] & 0.3282 & 0.1295 & 0.9046 & 1.2735 & 0.060 \\
GPT-4o & JSON-Direct & 500/500 & 0.9997 [0.9990,1.0000] & 0.9183 [0.9125,0.9235] & 0.1429 & 0.0035 & 0.9683 & 1.5828 & 0.000 \\
GPT-4o & JSON-CoT & 500/500 & 0.9922 [0.9844,0.9984] & 0.9723 [0.9593,0.9831] & 0.0378 & 0.0089 & 0.9389 & 1.5848 & 0.000 \\
GPT-4o & Direct & 500/500 & 0.9990 [0.9979,0.9998] & 0.8715 [0.8633,0.8796] & 0.2265 & 0.0067 & 0.9651 & 1.5801 & 0.000 \\
GPT-4o & Direct-CoT & 500/500 & 0.9979 [0.9952,1.0000] & 0.9949 [0.9907,0.9983] & 0.0065 & 0.0017 & 0.9846 & 1.5850 & 0.000 \\
GPT-4o & MCW & 500/500 & 0.9964 [0.9958,0.9970] & 0.8509 [0.8491,0.8529] & 0.2596 & 0.0293 & 0.9938 & 1.5806 & 0.000 \\
GPT-4o & MCW-CoT & 500/500 & 0.9828 [0.9727,0.9917] & 0.9629 [0.9475,0.9770] & 0.0402 & 0.0335 & 0.9358 & 1.5598 & 0.040 \\
GPT-4.1-mini & Direct-Sample & 500/500 & 0.9045 [0.8866,0.9205] & 0.8154 [0.7931,0.8365] & 0.1630 & 0.1752 & 0.8540 & 1.0518 & 0.180 \\
GPT-4.1-mini & JSON-Direct & 500/500 & 0.9885 [0.9830,0.9933] & 0.9789 [0.9701,0.9865] & 0.0144 & 0.0143 & 1.0000 & 1.5848 & 0.000 \\
GPT-4.1-mini & JSON-CoT & 500/500 & 0.9986 [0.9964,1.0000] & 0.9935 [0.9893,0.9971] & 0.0097 & 0.0036 & 0.9805 & 1.5848 & 0.000 \\
GPT-4.1-mini & Direct & 500/500 & 0.9930 [0.9866,0.9967] & 0.9721 [0.9646,0.9790] & 0.0382 & 0.0310 & 0.9834 & 1.5480 & 0.000 \\
GPT-4.1-mini & Direct-CoT & 500/500 & 0.9990 [0.9975,0.9998] & 0.9930 [0.9891,0.9965] & 0.0112 & 0.0029 & 0.9826 & 1.5850 & 0.000 \\
GPT-4.1-mini & MCW & 499/500 & 0.9881 [0.9854,0.9908] & 0.9208 [0.9072,0.9339] & 0.1050 & 0.0515 & 0.9800 & 1.5396 & 0.000 \\
GPT-4.1-mini & MCW-CoT & 500/500 & 0.9967 [0.9951,0.9978] & 0.9940 [0.9907,0.9965] & 0.0051 & 0.0230 & 0.9940 & 1.5751 & 0.000 \\
GPT-4o-mini & Direct-Sample & 500/500 & 0.8907 [0.8754,0.9058] & 0.8530 [0.8376,0.8669] & 0.0739 & 0.1743 & 0.7511 & 0.9538 & 0.420 \\
GPT-4o-mini & JSON-Direct & 500/500 & 0.9938 [0.9925,0.9949] & 0.8820 [0.8787,0.8854] & 0.2050 & 0.0376 & 0.9881 & 1.5370 & 0.000 \\
GPT-4o-mini & JSON-CoT & 500/500 & 0.9184 [0.9008,0.9359] & 0.8850 [0.8632,0.9073] & 0.0713 & 0.1167 & 0.8244 & 1.3831 & 0.340 \\
GPT-4o-mini & Direct & 500/500 & 0.9913 [0.9894,0.9929] & 0.8572 [0.8534,0.8610] & 0.2390 & 0.0481 & 0.9910 & 1.5287 & 0.000 \\
GPT-4o-mini & Direct-CoT & 500/500 & 0.9446 [0.9270,0.9617] & 0.9335 [0.9140,0.9532] & 0.0238 & 0.1044 & 0.9409 & 1.4111 & 0.260 \\
GPT-4o-mini & MCW & 500/500 & 0.9823 [0.9792,0.9852] & 0.8647 [0.8603,0.8686] & 0.2124 & 0.0620 & 0.9860 & 1.5635 & 0.000 \\
GPT-4o-mini & MCW-CoT & 500/500 & 0.8618 [0.8531,0.8687] & 0.8570 [0.8471,0.8647] & 0.0091 & 0.2380 & 0.9683 & 0.9213 & 1.000 \\
Gemini-3.5-FL & JSON-Direct & 500/500 & 0.9908 [0.9861,0.9948] & 0.8734 [0.8556,0.8908] & 0.1567 & 0.0129 & 0.9829 & 1.5848 & 0.000 \\
Gemini-3.5-FL & JSON-CoT & 500/500 & 0.9064 [0.8775,0.9330] & 0.9035 [0.8747,0.9308] & 0.0067 & 0.1512 & 0.9913 & 1.3224 & 0.440 \\
Gemini-3.5-FL & Direct & 500/500 & 0.9872 [0.9828,0.9913] & 0.9103 [0.8891,0.9280] & 0.1018 & 0.0270 & 0.9724 & 1.5705 & 0.000 \\
Gemini-3.5-FL & Direct-CoT & 500/500 & 0.9496 [0.9264,0.9720] & 0.9467 [0.9234,0.9696] & 0.0067 & 0.0748 & 0.9760 & 1.4663 & 0.200 \\
Gemini-3.5-FL & MCW & 500/500 & 0.9930 [0.9903,0.9953] & 0.9018 [0.8943,0.9091] & 0.1637 & 0.0395 & 0.9810 & 1.5460 & 0.000 \\
Gemini-3.5-FL & MCW-CoT & 500/500 & 0.9859 [0.9783,0.9924] & 0.8999 [0.8870,0.9126] & 0.1558 & 0.0186 & 0.9108 & 1.5789 & 0.000 \\
GPT-5-mini & JSON-Direct & 500/500 & 0.9956 [0.9935,0.9972] & 0.9900 [0.9871,0.9925] & 0.0107 & 0.0163 & 0.9803 & 1.5829 & 0.000 \\
GPT-5-mini & JSON-CoT & 500/500 & 0.9622 [0.9373,0.9832] & 0.9594 [0.9356,0.9800] & 0.0052 & 0.0641 & 0.9911 & 1.4747 & 0.180 \\
GPT-5-mini & Direct & 500/500 & 0.9809 [0.9774,0.9841] & 0.9665 [0.9621,0.9707] & 0.0285 & 0.0768 & 0.9644 & 1.5273 & 0.000 \\
GPT-5-mini & Direct-CoT & 500/500 & 0.9123 [0.8845,0.9405] & 0.9123 [0.8845,0.9405] & 0.0000 & 0.1605 & 0.9982 & 1.3128 & 0.400 \\
GPT-5-mini & MCW & 500/500 & 0.9860 [0.9839,0.9880] & 0.9234 [0.9144,0.9315] & 0.1086 & 0.0617 & 0.9753 & 1.5507 & 0.000 \\
GPT-5-mini & MCW-CoT & 500/500 & 0.9768 [0.9643,0.9867] & 0.9768 [0.9643,0.9867] & 0.0000 & 0.0730 & 0.9780 & 1.4823 & 0.060 \\
GPT-OSS-120B & JSON-Direct & 500/500 & 0.9984 [0.9977,0.9990] & 0.8680 [0.8629,0.8736] & 0.2319 & 0.0107 & 0.9718 & 1.5810 & 0.000 \\
\bottomrule
\end{tabular}
\caption{Master defined-domain results across all 81 Act I \texttt{(model, arm)} runs (Part 1 of 2: runs 1--41; $B=2{,}000$, \texttt{seed=20261107}).}
\label{tab:master_81}
\end{table*}
\begin{table*}[t]
\centering
\tiny
\renewcommand{\arraystretch}{0.88}
\setlength{\tabcolsep}{2.4pt}
\begin{tabular}{lllrrrrrrr}
\toprule
Model & Arm & Parsed/Rec & C2\_def [95\% CI] & C3\_def [95\% CI] & $p_{\text{invalid}}$ & HSw\_def & OrdC & $H_0$ & $\text{LM}_0$ \\
\midrule
GPT-OSS-120B & JSON-CoT & 500/500 & 1.0000 [1.0000,1.0000] & 0.9085 [0.9000,0.9176] & 0.1598 & 0.0014 & 0.9364 & 1.5848 & 0.000 \\
GPT-OSS-120B & Direct & 500/500 & 0.9935 [0.9926,0.9943] & 0.8716 [0.8664,0.8765] & 0.2175 & 0.0360 & 0.9663 & 1.5741 & 0.000 \\
GPT-OSS-120B & MCW & 500/500 & 0.9912 [0.9898,0.9926] & 0.8500 [0.8440,0.8558] & 0.2431 & 0.0470 & 0.9765 & 1.5218 & 0.000 \\
GPT-OSS-120B & MCW-CoT & 500/500 & 0.9924 [0.9912,0.9936] & 0.9848 [0.9821,0.9876] & 0.0139 & 0.0515 & 0.9741 & 1.5427 & 0.000 \\
Qwen3-32B-Think & JSON-Direct & 494/500 & 0.9979 [0.9956,0.9997] & 0.9878 [0.9826,0.9921] & 0.0187 & 0.0070 & 0.9736 & 1.5818 & 0.000 \\
Qwen3-32B-Think & JSON-CoT & 500/500 & 0.9992 [0.9990,0.9995] & 0.9992 [0.9990,0.9995] & 0.0000 & 0.0051 & 0.9994 & 1.5850 & 0.000 \\
Gemma-4-31B & JSON-Direct & 500/500 & 1.0000 [1.0000,1.0000] & 1.0000 [1.0000,1.0000] & 0.0000 & 0.0025 & 1.0000 & 1.5848 & 0.000 \\
Gemma-4-31B & JSON-CoT & 500/500 & 1.0000 [1.0000,1.0000] & 0.9970 [0.9940,0.9991] & 0.0052 & 0.0025 & 0.9936 & 1.5848 & 0.000 \\
Gemma-4-31B & Direct & 500/500 & 1.0000 [1.0000,1.0000] & 0.9014 [0.8934,0.9097] & 0.1730 & 0.0000 & 0.9709 & 1.5850 & 0.000 \\
Gemma-4-31B & MCW & 295/295 & 0.9991 [0.9986,0.9995] & 0.8888 [0.8825,0.8954] & 0.1957 & 0.0135 & 0.9940 & 1.5807 & 0.000 \\
Gemma-4-31B & MCW-CoT & 411/411 & 0.9999 [0.9998,0.9999] & 0.9002 [0.8918,0.9096] & 0.1757 & 0.0049 & 0.9766 & 1.5842 & 0.000 \\
Qwen3-32B & JSON-Direct & 500/500 & 0.9863 [0.9820,0.9907] & 0.9820 [0.9780,0.9861] & 0.0080 & 0.0263 & 0.9956 & 1.5769 & 0.000 \\
Qwen3-32B & JSON-CoT & 500/500 & 0.9907 [0.9875,0.9937] & 0.9868 [0.9811,0.9920] & 0.0097 & 0.0372 & 0.9733 & 1.5663 & 0.000 \\
Qwen3-32B & Direct & 451/458 & 0.9983 [0.9963,0.9997] & 0.9853 [0.9801,0.9899] & 0.0238 & 0.0065 & 0.9631 & 1.5807 & 0.000 \\
Qwen3-8B & JSON-Direct & 500/500 & 0.9828 [0.9783,0.9868] & 0.9413 [0.9345,0.9485] & 0.0785 & 0.0519 & 0.9404 & 1.5698 & 0.000 \\
Qwen3-8B & JSON-CoT & 467/467 & 0.9690 [0.9596,0.9774] & 0.9351 [0.9213,0.9486] & 0.0683 & 0.0441 & 0.8626 & 1.5712 & 0.000 \\
Qwen2.5-32B & JSON-Direct & 500/500 & 0.9991 [0.9988,0.9994] & 0.9497 [0.9463,0.9530] & 0.0864 & 0.0059 & 1.0000 & 1.5848 & 0.000 \\
Qwen2.5-32B & JSON-CoT & 500/500 & 0.8325 [0.8113,0.8575] & 0.8325 [0.8113,0.8575] & 0.0000 & 0.2805 & 1.0000 & 1.0933 & 0.800 \\
Qwen2.5-7B & JSON-Direct & 500/500 & 0.9738 [0.9698,0.9775] & 0.8942 [0.8887,0.8997] & 0.1481 & 0.0811 & 0.9389 & 1.5300 & 0.000 \\
Qwen2.5-7B & JSON-CoT & 500/500 & 0.8061 [0.7807,0.8310] & 0.7810 [0.7558,0.8055] & 0.0598 & 0.2866 & 0.8401 & 1.0819 & 0.820 \\
Qwen2.5-7B & Direct & 500/500 & 0.9640 [0.9555,0.9712] & 0.8321 [0.8243,0.8402] & 0.2325 & 0.0865 & 0.8925 & 1.5427 & 0.000 \\
Qwen2.5-7B & MCW & 500/500 & 0.9728 [0.9683,0.9770] & 0.8129 [0.8065,0.8190] & 0.2769 & 0.0705 & 0.9161 & 1.5780 & 0.000 \\
Qwen2.5-7B & MCW-CoT & 486/500 & 0.7274 [0.6974,0.7591] & 0.6749 [0.6464,0.7057] & 0.1214 & 0.3526 & 0.6669 & 1.0083 & 0.960 \\
Ministral-8B & JSON-Direct & 500/500 & 0.9828 [0.9779,0.9863] & 0.9116 [0.9067,0.9159] & 0.1334 & 0.0625 & 0.9677 & 1.5840 & 0.000 \\
Ministral-8B & JSON-CoT & 500/500 & 0.9442 [0.9331,0.9545] & 0.9063 [0.8906,0.9206] & 0.0921 & 0.0486 & 0.8696 & 1.5849 & 0.000 \\
Ministral-8B & Direct & 500/500 & 0.9825 [0.9762,0.9877] & 0.9253 [0.9142,0.9356] & 0.0944 & 0.0570 & 0.9649 & 1.5509 & 0.000 \\
Ministral-8B & Direct-CoT & 500/500 & 0.9852 [0.9687,0.9967] & 0.9822 [0.9644,0.9949] & 0.0081 & 0.0226 & 0.9760 & 1.5599 & 0.040 \\
Ministral-8B & MCW & 494/500 & 0.9896 [0.9881,0.9911] & 0.8670 [0.8563,0.8772] & 0.1948 & 0.0489 & 0.9479 & 1.5680 & 0.000 \\
Ministral-8B & MCW-CoT & 498/500 & 0.9962 [0.9944,0.9972] & 0.9954 [0.9920,0.9971] & 0.0019 & 0.0299 & 0.9967 & 1.5781 & 0.000 \\
Qwen3-Coder-30B & JSON-Direct & 500/500 & 0.9993 [0.9988,0.9997] & 0.9182 [0.9121,0.9239] & 0.1426 & 0.0042 & 0.9683 & 1.5848 & 0.000 \\
Qwen3-Coder-30B & JSON-CoT & 500/500 & 0.9767 [0.9697,0.9832] & 0.9277 [0.9083,0.9440] & 0.0894 & 0.0194 & 0.8797 & 1.5850 & 0.000 \\
Qwen3-Coder-30B & Direct & 500/500 & 0.9961 [0.9933,0.9984] & 0.8181 [0.8131,0.8234] & 0.3128 & 0.0097 & 0.9763 & 1.5806 & 0.000 \\
Qwen3-Coder-30B & MCW & 496/500 & 0.9818 [0.9787,0.9846] & 0.8267 [0.8211,0.8322] & 0.2716 & 0.0661 & 0.9684 & 1.5658 & 0.000 \\
Qwen3-Coder-30B & MCW-CoT & 500/500 & 0.9886 [0.9835,0.9932] & 0.9112 [0.8970,0.9254] & 0.1380 & 0.0251 & 0.9125 & 1.5776 & 0.000 \\
Codestral & JSON-Direct & 500/500 & 0.9895 [0.9826,0.9956] & 0.9443 [0.9348,0.9518] & 0.0756 & 0.0112 & 0.9739 & 1.5848 & 0.000 \\
Codestral & JSON-CoT & 500/500 & 0.9160 [0.8963,0.9353] & 0.8665 [0.8427,0.8904] & 0.1095 & 0.1050 & 0.8407 & 1.4562 & 0.220 \\
Codestral & Direct & 500/500 & 0.9819 [0.9720,0.9905] & 0.9426 [0.9299,0.9538] & 0.0696 & 0.0214 & 0.9395 & 1.5847 & 0.000 \\
Codestral & Direct-CoT & 500/500 & 0.9640 [0.9542,0.9729] & 0.9329 [0.9186,0.9466] & 0.0722 & 0.0357 & 0.8901 & 1.5850 & 0.000 \\
Codestral & MCW & 500/500 & 0.9751 [0.9700,0.9794] & 0.9029 [0.8928,0.9130] & 0.1314 & 0.0766 & 0.9208 & 1.5492 & 0.000 \\
Codestral & MCW-CoT & 500/500 & 0.9406 [0.9284,0.9525] & 0.8720 [0.8524,0.8912] & 0.1477 & 0.0722 & 0.8192 & 1.5752 & 0.000 \\
\bottomrule
\end{tabular}
\caption{Master defined-domain results across all 81 Act I \texttt{(model, arm)} runs (Part 2 of 2: runs 42--81).}
\end{table*}

\section{Track~A3 Token Quality Audit}
\label{app:a3quality}
Table~\ref{tab:a3_quality_audit} reports full \texttt{top\_logprobs=20} normalization mass diagnostics and case-sensitivity checks. As warned in Section~\ref{sec:boundaries}, pre-averaging \texttt{C0\_Logprobs\_ABC} across rotations before evaluating $C_2$ artificially inflates consistency (e.g., GPT-4.1 rises from $0.7775$ to $0.9543$; Table~\ref{tab:abc_per_rotation}) and is retained strictly as a negative measurement example.

\begin{table*}[t]
\centering
\tiny
\renewcommand{\arraystretch}{0.88}
\setlength{\tabcolsep}{3.4pt}
\begin{tabular}{llrrrrrr}
\toprule
Model & Subset & Quality Pass & Captured Mass & Residual Mass & Ambig.\ Mass & Case-Sens.\ JSD & Case-Sens.\ $\Delta\beta$ \\
\midrule
GPT-4.1 & Direct-48 & 480/480 & 1.0000 & 0.00000 & 0.00000 & 0.0000 & -2.0e-06 \\
GPT-4.1 & ABC-cyc-50 & 500/500 & 1.0000 & 0.00000 & 0.00000 & --- & --- \\
GPT-4o & Direct-48 & 480/480 & 1.0000 & 0.00000 & 0.00000 & 0.0000 & -1.0e-06 \\
GPT-4o & ABC-cyc-50 & 500/500 & 1.0000 & 0.00000 & 0.00000 & --- & --- \\
GPT-4.1-mini & Direct-48 & 480/480 & 0.9999 & 0.00001 & 0.00000 & 0.0000 & -8.0e-06 \\
GPT-4.1-mini & ABC-cyc-50 & 500/500 & 1.0000 & 0.00000 & 0.00000 & --- & --- \\
GPT-4o-mini & Direct-48 & 480/480 & 0.9999 & 0.00000 & 0.00000 & 0.0000 & +1.0e-06 \\
GPT-4o-mini & ABC-cyc-50 & 500/500 & 1.0000 & 0.00000 & 0.00000 & --- & --- \\
\bottomrule
\end{tabular}
\caption{Per-model rounded means for Track~A3 token-normalization quality audit across all 8 \texttt{top\_logprobs=20} runs ($4{,}000$ lines / $8{,}000$ nominal calls; $500/500$ parsed). Frozen per-item gate criteria require structural validity (non-empty $\le 20$ unique finite \texttt{top\_logprobs} entries $\le 10^{-6}$, $\text{total top-20 mass}\le 1.0001$), $\text{captured target mass}\ge 0.80$, $\text{residual}\le 0.05$, $\text{unmapped top-20 mass}\le 0.15$, and $\text{ambiguous}\le 0.005$ (480/480 pass; per-item extrema: min captured $0.981811$ on GPT-4o-mini, max residual $0.000267$ on GPT-4.1-mini). Case-sensitive sensitivity yields $\text{JSD}=0.0000$ bits on \texttt{Direct-48}.}
\label{tab:a3_quality_audit}
\end{table*}

\section{Five-Candidate MCV Collapse and Reproducibility}
\label{app:logprob}
Table~\ref{tab:mcv_24} details within-call estimators ($M_W, M_U$, Top-1, row-normalized) across all 24 \texttt{JOINT\_MULTI*} runs (11,679 accepted responses, 479 identical-5 collapses).

\begin{table*}[t]
\centering
\tiny
\renewcommand{\arraystretch}{0.88}
\setlength{\tabcolsep}{2.4pt}
\begin{tabular}{llrrrrrrr}
\toprule
Model & Arm & $M_W$ C2 & $M_U$ C2 & Top-1 C2 & RN C2 & $M_W$ HSw & wSD/uSD & rowBad/zero/wBad/id5 \\
\midrule
GPT-4.1 & MCW & 0.9924 & 0.9933 & 0.9688 & 0.9924 & 0.0462 & 9.80/12.47 & 0/0/0/0 \\
GPT-4.1 & MCW-CoT & 0.9986 & 0.9981 & 0.9978 & 0.9986 & 0.0144 & 7.06/9.13 & 0/0/0/0 \\
GPT-4o & MCW & 0.9964 & 0.9969 & 0.9877 & 0.9964 & 0.0293 & 6.85/7.03 & 0/0/0/0 \\
GPT-4o & MCW-CoT & 0.9828 & 0.9828 & 0.9817 & 0.9828 & 0.0335 & 6.35/6.97 & 0/0/0/0 \\
GPT-4.1-mini & MCW & 0.9881 & 0.9892 & 0.9776 & 0.9881 & 0.0515 & 8.95/9.55 & 0/0/0/0 \\
GPT-4.1-mini & MCW-CoT & 0.9967 & 0.9966 & 0.9961 & 0.9967 & 0.0230 & 5.10/5.36 & 0/0/0/0 \\
GPT-4o-mini & MCW & 0.9823 & 0.9796 & 0.9708 & 0.9823 & 0.0620 & 9.72/10.48 & 0/0/0/0 \\
GPT-4o-mini & MCW-CoT & 0.8618 & 0.8548 & 0.8840 & 0.8618 & 0.2380 & 6.17/6.12 & 0/0/0/0 \\
GPT-5-mini & MCW & 0.9860 & 0.9904 & 0.9092 & 0.9860 & 0.0617 & 16.36/16.64 & 0/0/0/0 \\
GPT-5-mini & MCW-CoT & 0.9768 & 0.9760 & 0.9763 & 0.9768 & 0.0730 & 1.00/1.10 & 1/0/0/445 \\
Gemini-3.5-FL & MCW & 0.9930 & 0.9944 & 0.9814 & 0.9930 & 0.0395 & 11.82/13.04 & 0/0/0/0 \\
Gemini-3.5-FL & MCW-CoT & 0.9859 & 0.9860 & 0.9857 & 0.9859 & 0.0186 & 4.45/5.33 & 2/0/0/16 \\
GPT-OSS-120B & MCW & 0.9912 & 0.9911 & 0.9782 & 0.9912 & 0.0470 & 11.25/11.73 & 0/0/0/0 \\
GPT-OSS-120B & MCW-CoT & 0.9924 & 0.9919 & 0.9903 & 0.9924 & 0.0515 & 3.87/4.11 & 0/0/0/0 \\
Codestral & MCW & 0.9751 & 0.9771 & 0.9444 & 0.9750 & 0.0766 & 11.48/12.44 & 18/3/0/16 \\
Codestral & MCW-CoT & 0.9406 & 0.9372 & 0.9435 & 0.9406 & 0.0722 & 6.96/8.12 & 0/0/0/0 \\
Ministral-8B & MCW & 0.9896 & 0.9896 & 0.9664 & 0.9896 & 0.0489 & 10.74/11.53 & 0/0/0/0 \\
Ministral-8B & MCW-CoT & 0.9962 & 0.9961 & 0.9910 & 0.9962 & 0.0299 & 6.99/7.99 & 0/0/0/0 \\
Qwen3-Coder-30B & MCW & 0.9818 & 0.9822 & 0.9760 & 0.9818 & 0.0661 & 6.64/7.27 & 0/0/1/0 \\
Qwen3-Coder-30B & MCW-CoT & 0.9886 & 0.9900 & 0.9872 & 0.9886 & 0.0251 & 4.76/5.37 & 0/0/1/1 \\
Qwen2.5-7B & MCW & 0.9728 & 0.9748 & 0.9483 & 0.9728 & 0.0705 & 8.92/8.97 & 32/0/23/0 \\
Qwen2.5-7B & MCW-CoT & 0.7274 & 0.7276 & 0.7275 & 0.7274 & 0.3526 & 5.25/5.32 & 34/0/17/1 \\
Gemma-4-31B & MCW & 0.9991 & 0.9957 & 0.9993 & 0.9991 & 0.0135 & 11.13/13.75 & 0/0/0/0 \\
Gemma-4-31B & MCW-CoT & 0.9999 & 0.9994 & 1.0000 & 0.9999 & 0.0049 & 5.45/7.14 & 0/0/0/0 \\
\bottomrule
\end{tabular}
\caption{Complete 5-candidate MCV sub-estimator and identical-collapse diagnostics across all 24 \texttt{JOINT\_MULTI*} runs (11,679 accepted responses). Notice GPT-5-mini \texttt{MCW-CoT} collapses to 5 identical rows in 445/500 contexts (89.00\%).}
\label{tab:mcv_24}
\end{table*}

\paragraph{Code and Artifact Availability.}
Code, scripts, and verification artifacts are publicly available at \url{https://github.com/asj252/llm-judgment-studies}.
\end{document}